\documentclass[11pt]{article}

\usepackage[preprint]{acl}

\usepackage{enumitem}
\setlist[enumerate]{topsep=2pt,itemsep=1pt,parsep=0pt,partopsep=0pt}

\usepackage{booktabs,etoolbox,float,tabularx}

\AtBeginEnvironment{table}{\small}
\AtBeginEnvironment{table*}{\small}

\renewcommand{\arraystretch}{1.1}

\usepackage{times,latexsym}
\usepackage[T1]{fontenc}
\usepackage[utf8]{inputenc}
\usepackage{microtype}
\usepackage{graphicx}
\usepackage{amsmath,amssymb}
\usepackage{url,listings,xcolor,multirow}

\definecolor{codegreen}{rgb}{0,0.6,0}
\definecolor{codegray}{rgb}{0.5,0.5,0.5}
\definecolor{codepurple}{rgb}{0.58,0,0.82}
\definecolor{backcolour}{rgb}{0.95,0.95,0.92}

\lstdefinestyle{mystyle}{
    backgroundcolor=\color{backcolour},
    commentstyle=\color{codegreen},
    keywordstyle=\color{magenta},
    numberstyle=\tiny\color{codegray},
    stringstyle=\color{codepurple},
    basicstyle=\ttfamily\small,
    columns=fullflexible,
    breakatwhitespace=true,
    breaklines=true,
    captionpos=b,
    keepspaces=true,
    numbers=left,
    numbersep=5pt,
    showspaces=false,
    showstringspaces=false,
    showtabs=false,
    tabsize=2
}

\let\cite\citep
\hypersetup{
  pdftitle={MSFC: Learning Utility-Aware Context Selection
for Tool Calling in Large Language Models},
  pdfauthor={Shiwei Chen and Qian Chen}
}

\title{MSFC: Learning Utility-Aware Context Selection\\for Tool Calling in Large Language Models}

\author{
  Shiwei Chen\textsuperscript{*} \qquad Qian Chen \\[2pt]
  {\normalfont\normalsize
    Department of Electrical, Electronic, and Information Engineering} \\
  {\normalfont\normalsize
    ``Guglielmo Marconi'' (DEI), University of Bologna, Bologna, Italy} \\[2pt]
  {\normalfont\small
    \hypersetup{urlcolor=black}
    \texttt{\href{mailto:Shiwei.Chen@studio.unibo.it}{Shiwei.Chen@studio.unibo.it}}
    \quad
    \texttt{\href{mailto:Qian.Chen3@unibo.it}{Qian.Chen3@unibo.it}}
    \quad
    \textit{(*Corresponding author)}}
}

\begin{document}
\lefthyphenmin=2
\righthyphenmin=3
\hyphenation{MSFC re-rank-er re-rank-ers re-rank-ing re-rank re-ranks}
\maketitle

\begin{abstract}
Equipping large language models (LLMs) with reliable function-calling capabilities remains challenging due to the mismatch between semantic similarity and the actual utility of in-context demonstrations. In this work, we propose \textbf{Memory-Selection-based Function Calling (MSFC)}, a parameter-efficient framework that improves tool invocation via utility-aware memory selection at inference time. MSFC first retrieves candidate demonstrations from a memory bank and then applies a learned reranker to estimate their structured-call utility, aligning memory selection with function-name correctness and argument grounding rather than surface-level similarity alone. The selected memory items are subsequently integrated into structured prompts to guide LLMs in producing accurate function names and arguments. To support rigorous evaluation, we construct a unified benchmark from ToolACE, Hammer, and xLAM, and use complementary metrics, \textbf{Acc-L0} and \textbf{Acc-L1}, to capture exact-match correctness and fine-grained argument-level accuracy under heterogeneous function schemas. Across three Qwen3.5 model sizes, MSFC scores higher on both metrics than \textbf{Zero-Memory}, \textbf{Static-Memory}, \textbf{Dense-Select}, \textbf{Sparse-Select (BM25)}, and the two cluster-based baselines. On Qwen3.5-9B, selecting four demonstrations yields higher scores than selecting one or eight from a pool of 32 candidates.
\end{abstract}

\section{Introduction}

Large language models (LLMs) have become a general interface for many natural language processing tasks, largely due to large-scale pretraining and strong in-context generalization~\citep{qin2024largelanguagemodelsmeet}. Beyond generating free-form text, LLMs are increasingly expected to act as tool-augmented agents that interact with external systems through structured function calls.

Function calling requires a model to generate executable function names and grounded arguments under a given tool schema. In more complex settings, the model may also need to produce serial, parallel, or nested call sequences with inter-call dependencies~\citep{basu-etal-2025-nestful}. This capability is essential for applying LLMs to real-world tasks such as information retrieval, data processing, and multi-step decision making.

Despite recent progress, reliable function calling remains difficult. Models can be sensitive to superficial changes in tool descriptions, overfit to naming conventions, or produce arguments that are inconsistent with heterogeneous schemas~\citep{ICLR2025_d45e0bfb,faghih-etal-2025-tool}. These issues are especially pronounced when the LLM must generalize without task-specific fine-tuning.

Existing methods mainly include supervised tool learning, generative or retrieval-based tool selection, and inference-time contextual adaptation~\citep{wang2025toolgen,qin2025meta}. Supervised tool learning and some generative approaches update model parameters. Inference-time contextual adaptation uses retrieved context or demonstrations with a frozen LLM backbone. In this work, we focus on the inference-time setting and study function calling through the lens of \textit{memory selection}.

A key limitation of existing memory-based approaches is that semantic similarity does not necessarily imply usefulness for function calling. A retrieved demonstration may be lexically or semantically close to the query but still fail to help the model choose the correct function or ground its arguments. This mismatch motivates utility-aware memory selection, where demonstrations are selected according to their expected contribution to structured-call correctness rather than surface similarity alone~\citep{Du_Wang_He_Liang_Wang_Li_Gui_Pan_Xu_Wong_2026,xu-etal-2025-alignment}.

We propose \textbf{Memory-Selection-based Function Calling (MSFC)}, an inference-time framework that improves function calling without updating the LLM backbone. Given a user query, MSFC first retrieves candidate memory items from a memory bank and then applies a learned reranker to estimate their downstream utility. The highest-scoring memories are inserted into a structured prompt to guide the LLM in generating schema-consistent function calls.

For evaluation, we construct a unified benchmark from ToolACE, Hammer, and xLAM, covering diverse function schemas and data distributions~\citep{liu2024toolace,ICLR2025_d45e0bfb,zhang-etal-2025-xlam}. We further use two complementary metrics: \textbf{Acc-L0}, which measures exact-match function-call correctness, and \textbf{Acc-L1}, which evaluates fine-grained correctness over function names and arguments.

Across three Qwen3.5 model sizes on the pooled benchmark, MSFC achieves higher Acc-L0 and Acc-L1 scores than \textbf{Zero-Memory}, \textbf{Static-Memory}, \textbf{Dense-Select}, \textbf{Sparse-Select (BM25)}, and the two cluster-based baselines. Further analyses indicate that simply increasing the number of demonstrations does not always improve performance.

Our contributions are as follows.
\begin{enumerate}
\item We formulate function calling as a utility-aware memory selection problem for frozen LLM backbones.
\item We propose MSFC, which retrieves and reranks memory items according to their estimated structured-call utility.
\item We use Acc-L0 and Acc-L1 to jointly assess exact-match correctness and fine-grained function-call quality.
\item We conduct extensive experiments and analyses showing that utility-aware memory selection improves function calling on the pooled benchmark across three Qwen3.5 model sizes.
\end{enumerate}

\begin{figure*}[t]
\centering
\includegraphics[width=0.99\textwidth]{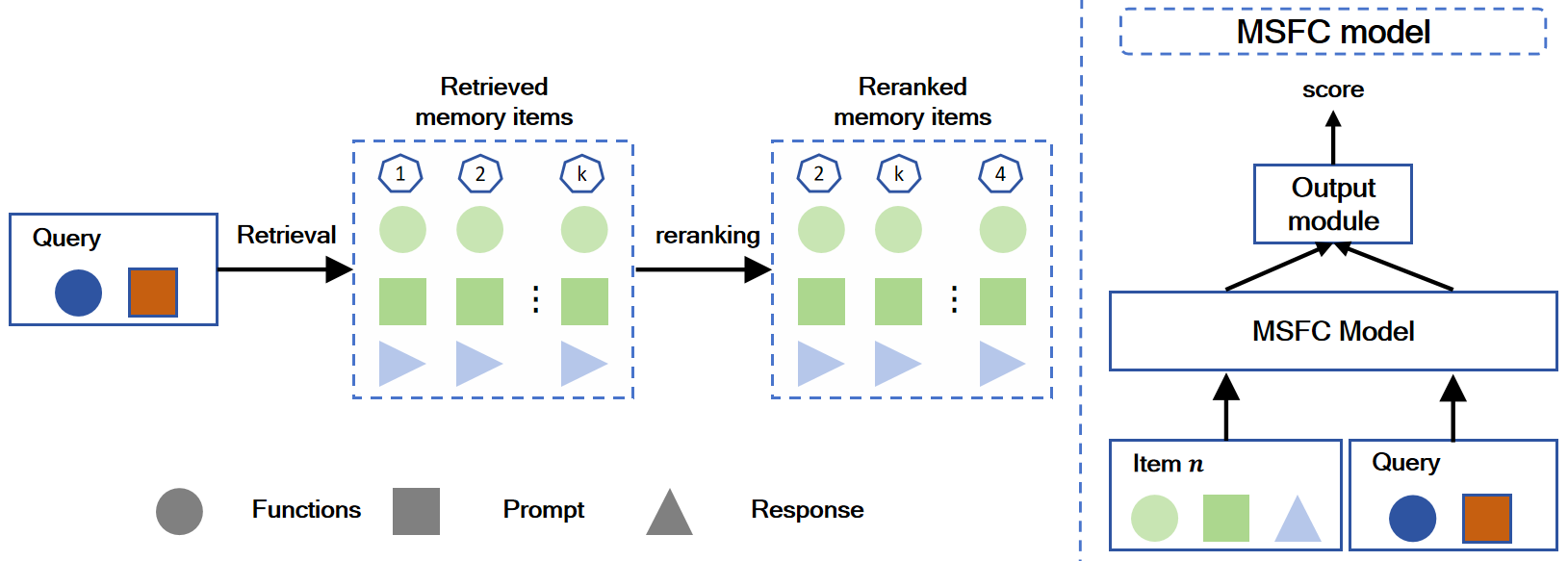}
\caption{Our Memory-Selection-based Function Calling (MSFC) framework. The labels on individual items denote example identifiers. The reranker scores each of the $n$ candidates, and the top $k$ items enter the prompt.}
\label{fig:framework}

\end{figure*}

\section{Related Work}
\label{sec1}

\subsection{Function Calling in Large Language Models}
\label{subsec1}

Function calling extends large language models (LLMs) from open-ended text generation to structured interaction with external tools, where a model must produce executable function names and grounded arguments under a given schema. This capability is central to tool-augmented agents, enabling information retrieval, decision making, and multi-step task execution through external APIs~\citep{qin2024toollearningfoundationmodels,basu-etal-2025-nestful}. Correspondingly, evaluation has progressed from simple single-call settings to more realistic scenarios involving retrieve-then-call pipelines, serial or parallel tool use, schema- or AST-level validity, nested calls, abstention, and hallucination-aware reliability~\citep{li2023api,patil2025berkeley,basu-etal-2025-nestful,ICLR2025_d45e0bfb,ross2025when2call,xu2025reducing}. These studies show that function calling is not merely a text generation problem, but a structured prediction task requiring accurate intent understanding, function selection, and argument grounding.

Existing methods for improving function calling can be broadly divided into parameter-updating and inference-time approaches. Parameter-updating approaches train or align LLMs on curated tool-use data, improving tool invocation but often requiring costly supervision and showing limited robustness across heterogeneous schemas. ToolGen formulates tool retrieval and invocation as generation, while Meta-Tool retrieves tools from open-world libraries before execution~\citep{wang2025toolgen,qin2025meta}. In contrast, inference-time methods rely on prompt design, retrieved demonstrations, or structured prompting without modifying the backbone model~\citep{li2023api,Qu_2025}. Although such methods are lightweight and flexible, their effectiveness depends heavily on how contextual examples are selected. Most existing strategies use static, heuristic, or similarity-based selection, which may fail to identify examples that are truly useful for downstream function-name prediction and argument grounding. This limitation motivates our utility-aware memory selection framework for frozen-LLM function calling.

\subsection{Memory Selection for Inference-Time Adaptation}
\label{subsec2}

Memory-based inference-time adaptation improves LLM predictions by retrieving external examples or experiences from a memory bank without updating the backbone model. Demonstration retrieval can use lexical or embedding similarity, or learn from language model feedback. EPR uses the conditional probability of the reference output to label examples~\citep{rubin2021learning}, while UDR uses feedback from a language model to train a listwise retriever~\citep{Li2023UnifiedDR}. Related methods learn task-specific representations or optimize the choice of examples~\citep{hu2022context,li2024configure}. In parallel, memory-augmented agent frameworks maintain long-term or structured memories with update, forgetting, or abstraction mechanisms, enabling agents to reuse past interactions or distilled experience~\citep{zhong2024memorybank,xu2025mem,salama2025meminsight,wang2024agent}.

Despite this progress, existing memory selection methods often treat relevance as a proxy for usefulness. However, semantic similarity does not always translate into improved generation quality, especially for structured tasks such as function calling, where small errors in function names, argument keys, or argument values can invalidate the output~\citep{rubin2021learning,Li2023UnifiedDR}. Recent work also suggests that intent- and slot-aware selection can outperform similarity-only retrieval in memory-augmented agents~\citep{Du_Wang_He_Liang_Wang_Li_Gui_Pan_Xu_Wong_2026}. For tool calling, DRanker~\citep{dong2026dranker} retrieves and reranks demonstrations using a ranking objective with BARTScore supervision~\citep{yuan2021bartscore}. MSFC uses a related scoring architecture and rank weighting, with a structured utility signal based on function names, argument keys, and argument values.

\section{Methods}

Figure~\ref{fig:framework} illustrates the memory selection pipeline. Appendix~\ref{sec:appendix_toolcall} provides an illustrative prompt template and examples.

\subsection{Problem Formulation}

We study \textit{memory selection} for improving function calling in LLMs. Given a user query $x_q$ and a memory bank $\mathcal{Z} = \{z_j\}_{j=1}^{N}$, where each memory item $z_j = (x_j, y_j)$ consists of a query--response pair with a gold function-calling output $y_j$, the goal is to select a subset of memory items that maximizes the quality of the generated function call $\hat{y}_q$:
\begin{equation}
\hat{y}_q = \mathcal{M}(x_q, \mathcal{Z}_{\text{sel}}),
\end{equation}
where $\mathcal{M}$ denotes the LLM and $\mathcal{Z}_{\text{sel}} \subset \mathcal{Z}$ is the selected memory subset.

Unlike conventional similarity-based retrieval, we aim to select memory items that are \textit{utility-aware}, i.e., they directly improve generation quality for function calling.

\subsection{Utility-Oriented Evaluation of Memory Items}

A central challenge in memory selection is that semantic similarity does not necessarily reflect generation utility~\cite{Li2023UnifiedDR,rubin2021learning}. To quantify the usefulness of each memory item, we define a generation-based utility score.

During utility labeling, we exclude candidates that match the training example by sample ID, query text, or normalized query hash. Given a training query $x_q$ and a candidate memory item $z_j$, we construct a prompt using only $z_j$ and obtain the model-generated function call:
\begin{equation}
\hat{y}_{j} = \mathcal{M}(x_q, z_j).
\end{equation}

We then compare $\hat{y}_{j}$ with the ground-truth function call $y_q$. Since function calling is evaluated by structured validity rather than surface textual similarity, we use Acc-L1 as a task-level utility surrogate that rewards correct function selection and argument grounding, while complementing it with validity-oriented diagnostics inspired by recent function-calling evaluations that emphasize schema validity, abstention, and unnecessary tool-use cost~\cite{patil2025berkeley,xu-etal-2025-alignment}. The utility of $z_j$ for query $x_q$ is
\begin{equation}
s(z_j) = \text{Acc-L1}(y_q, \hat{y}_{j}),
\end{equation}
where Acc-L1 is the weighted score defined in Section~\ref{sec:metrics}. By default, utility labeling and final evaluation use the same scoring function. Selecting demonstrations at inference time requires no gold call for the test query.

We assign rank 1 to the highest utility. Tied candidates share the same rank. For the $n$ candidates of a query,
\begin{equation}
r_{\text{gen}}(z_j) = 1 + \sum_{\ell=1}^{n} \mathbf{1}\{s(z_\ell)>s(z_j)\}.
\end{equation}

For comparison, let $a_j=\operatorname{sim}(x_q,z_j)$ be the dense retrieval score. Its rank is
\begin{equation}
r_{\text{ret}}(z_j) = 1 + \sum_{\ell=1}^{n} \mathbf{1}\{a_\ell>a_j\},
\end{equation}
where $\operatorname{sim}$ denotes cosine similarity between the query embeddings $\mathcal{E}(x_q)$ and $\mathcal{E}(x_j)$ in the default setting.

For nonconstant rankings, the Spearman correlation measures the agreement between retrieval and utility,
\begin{equation}
\text{corr}_q = \text{Spearman}(r_{\text{gen}}, r_{\text{ret}}),
\label{eq:correlation}
\end{equation}
using average ranks for ties~\cite{dodge2008concise}. With fixed candidates, labels, and retrieval scores, this diagnostic is independent of the learned reranker.

\subsection{Memory Selection via Learned Reranking}

To bridge the gap between similarity and utility, we propose a trainable memory reranker that predicts the usefulness of each memory item conditioned on the query.

\paragraph{Model Architecture.}
We encode the query and the memory text separately. With the default query representation, the two vectors are
\begin{equation}
v_q = \mathcal{E}(x_q), \quad v_j = \mathcal{E}(x_j).
\end{equation}
We concatenate the representations and feed them into a scoring head:
\begin{equation}
\hat{s}(z_j) = \text{RerankHead}(\textbf{Concat}(v_q, v_j)),
\end{equation}
where $\text{RerankHead}(\cdot)$ is a multilayer perceptron (MLP) with two linear layers. For $d$-dimensional embeddings, the default scoring head has $2d$ inputs, 32 hidden units with ReLU activation, and a linear scalar output.

The predicted ranking is:
\begin{equation}
\hat{r}(z_j) = 1 + \sum_{\ell=1}^{n} \mathbf{1}\{\hat{s}(z_\ell)>\hat{s}(z_j)\}.
\end{equation}

\paragraph{Training Objective.}
We optimize the reranker to align $\hat{r}$ with $r_{\text{gen}}$ using a weighted pairwise ranking loss. Let $\mathcal{P}$ contain all within-query pairs $(i,j)$ with $s(z_i)>s(z_j)$, so that tied utilities are excluded. We pool these pairs across training queries, leaving the query index implicit. For nonempty $\mathcal P$, the loss is
\begin{equation}
\mathcal{L}_{r} = \frac{1}{|\mathcal{P}|}\sum_{(i,j)\in\mathcal{P}} m(i,j)\,[\hat{s}_j-\hat{s}_i]_+,
\label{eq:loss_function}
\end{equation}
where $\hat{s}_i=\hat{s}(z_i)$, $[a]_+=\max(0,a)$, and the weight encodes listwise supervision,
\begin{equation}
m(i,j) = \big[r_{\text{gen}}(z_j)^2-r_{\text{gen}}(z_i)^2\big]_+ .
\end{equation}
DRanker uses a related rank weighting~\citep{dong2026dranker}. Under our rank convention, a pair incurs a penalty when the lower-utility item receives a higher predicted score. With zero margin, tied predictions incur no penalty.

\subsection{Inference with Memory Selection}

At inference time, memory selection proceeds in two stages:

\begin{enumerate}
\item \textbf{Candidate Retrieval:} Retrieve the $n$ highest-scoring items under dense retrieval to form $\mathcal{Z}_{\text{cand}}$.
\item \textbf{Reranking and Selection:} Apply the trained reranker to obtain $\hat{s}(z_j)$ and select the top-$k$ memory items:
\begin{equation}
\mathcal{Z}_{\text{sel}} = \operatorname{Top}_{k}\big(\mathcal{Z}_{\text{cand}},\hat{s}\big).
\end{equation}
Here $\operatorname{Top}_{k}(A,f)$ returns the $k$ items in $A$ with the highest scores under $f$. The reranker preserves retrieval order when scores tie.
\end{enumerate}

The selected memory items are then inserted into a structured prompt to guide the LLM in generating schema-consistent function calls.

\subsection{Discussion}

MSFC learns a utility-aligned scoring function from the quality of calls generated with individual demonstrations. This score serves as a proxy for selecting multiple items. It does not model interactions among selected demonstrations. Small differences in argument values can affect both Acc-L0 and Acc-L1.

\section{Experiments}

\subsection{Datasets}

We construct a unified benchmark for evaluating memory selection in function calling by integrating three publicly available datasets: ToolACE \cite{liu2024toolace}, Hammer (Masked) \cite{ICLR2025_d45e0bfb}, and xLAM~\cite{zhang-etal-2025-xlam,liu2024apigen}. The split statistics in Table~\ref{tab:split_statistics} account for 1,759 instances.

The \textbf{memory bank} $\mathcal{Z}$ contains 1,408 instances and the IID \textbf{test set} contains 351. Within the memory bank, 1,268 instances form the reranker training split and 140 form the validation split. The 57 seen-tool and 294 unseen-tool instances partition the IID test set.

Four distinct test queries also occur in the reranker training split.

\subsection{Evaluation Metrics}
\label{sec:metrics}

We evaluate function calling using both accuracy-oriented metrics and validity-oriented diagnostics, following recent work on structured-call evaluation~\cite{patil2025berkeley}. Table~\ref{tab:metric_definitions} summarizes the definitions.

\paragraph{ACC-level 0 (Acc-L0).}
Acc-L0 measures exact-match accuracy. A prediction scores one if it parses successfully, passes the function-name and required-argument checks, and matches the gold call sequence after normalization, including all names, argument keys, and values. Otherwise it scores zero. By default, the order of calls matters, while the order of argument keys does not.

\paragraph{ACC-level 1 (Acc-L1).}
Acc-L1 evaluates fine-grained correctness by decomposing function calls into structured components. For a single example, the evaluator computes
\[
\mathrm{Acc\text{-}L1}=J(0.4 F_{\mathrm{name}}+0.3 F_{\mathrm{key}}+0.3 E_{\mathrm{val}}),
\]
where $J$ indicates successful parsing, $F_{\mathrm{name}}$ and $F_{\mathrm{key}}$ are the function-name and argument-key F1 scores, and $E_{\mathrm{val}}$ is the fraction of gold argument values matched exactly. A failed parse sets Acc-L1 to zero. The evaluator computes the component scores for every example and averages each metric over all examples in a run.

Structured-F1 measures overlap between indexed call and argument units. The JSON metric measures the fraction of outputs accepted by the function-call parser. The Schema check tests whether each parsed call names an available function and includes all required keys. An empty call list passes this check.

\newcommand{\best}[1]{\textcolor{red}{\textbf{#1}}}
\newcommand{\second}[1]{\textcolor{blue}{\textbf{#1}}}
\newcommand{\third}[1]{\textbf{#1}}

\begin{table*}[ht]
\centering
\scriptsize
\setlength{\tabcolsep}{4pt}
\renewcommand{\arraystretch}{1.2}
\begin{tabular}{llcccccccc}
\toprule
\textbf{LLM Model} & \textbf{Memory Selection Strategy}
& \textbf{Acc-L0} & \textbf{Acc-L1} & \textbf{ToolAcc}
& \textbf{Func-F1} & \textbf{ArgKey-F1} & \textbf{ArgVal-EM}
& \textbf{JSON} & \textbf{Schema} \\
\midrule

\multirow{9}{*}{Qwen3.5-4B}
& Zero-Memory          & 0.1738 & 0.3297 & 0.4362 & 0.4378 & 0.2807 & 0.2346 & \second{0.9772} & 0.4701 \\
& Static-Memory        & 0.5584 & 0.8392 & 0.9164 & 0.9195 & 0.8589 & \third{0.7125} & 0.9658 & \second{0.9772} \\
& Random-Memory        & \third{0.5670} & 0.8403 & 0.9164 & 0.9186 & \third{0.8639} & 0.7124 & 0.9658 & \second{0.9772} \\
& Cluster-Center       & 0.5356 & $\leq\!0.8452$ & 0.9267 & 0.9303 & \second{0.8707} & 0.7061 & \third{0.9744} & \best{0.9858} \\
& Cluster-Nearest      & 0.5527 & 0.8324 & 0.9150 & 0.9183 & 0.8508 & 0.6993 & 0.9630 & \third{0.9744} \\
& Sparse-Select-BM25   & 0.5470 & 0.8386 & \third{0.9288} & \third{0.9311} & 0.8573 & 0.6966 & \third{0.9744} & \third{0.9744} \\
& MMR-Select           & 0.5527 & 0.8402 & \second{0.9292} & \second{0.9316} & 0.8606 & 0.6979 & 0.9687 & \second{0.9772} \\
& Dense-Select         & \second{0.5698} & 0.8445 & 0.9283 & 0.9302 & 0.8607 & \second{0.7141} & 0.9687 & \second{0.9772} \\
& \textbf{MSFC (ours)} & \best{0.5755} & \best{0.8585} & \best{0.9440} & \best{0.9463} & \best{0.8741} & \best{0.7290} & \best{0.9858} & \best{0.9858} \\

\midrule

\multirow{9}{*}{Qwen3.5-9B}
& Zero-Memory          & 0.3134 & 0.4721 & 0.5123 & 0.5142 & 0.4874 & 0.4006 & 0.9886 & 0.5499 \\
& Static-Memory        & 0.5926 & 0.8760 & 0.9568 & 0.9596 & 0.8999 & 0.7406 & \second{0.9943} & \second{0.9972} \\
& Random-Memory        & 0.5869 & 0.8737 & 0.9554 & 0.9587 & 0.9030 & 0.7311 & \best{1.0000} & 0.9915 \\
& Cluster-Center       & 0.5869 & 0.8764 & 0.9582 & 0.9615 & 0.9054 & 0.7337 & \second{0.9943} & \second{0.9972} \\
& Cluster-Nearest      & \third{0.6040} & \third{0.8843} & \second{0.9653} & \second{0.9682} & \second{0.9155} & \third{0.7413} & \second{0.9943} & \second{0.9972} \\
& Sparse-Select-BM25   & 0.5954 & 0.8785 & 0.9577 & 0.9611 & 0.9065 & 0.7404 & \third{0.9915} & \third{0.9943} \\
& MMR-Select           & 0.5897 & 0.8806 & 0.9596 & 0.9634 & 0.9129 & 0.7379 & \third{0.9915} & \second{0.9972} \\
& Dense-Select         & \second{0.6211} & \second{0.8854} & \third{0.9620} & \third{0.9649} & \third{0.9134} & \second{0.7516} & \second{0.9943} & 0.9915 \\
& \textbf{MSFC (ours)} & \best{0.6339} & \best{0.8974} & \best{0.9720} & \best{0.9763} & \best{0.9266} & \best{0.7629} & \best{1.0000} & \best{1.0000} \\

\midrule

\multirow{9}{*}{Qwen3.5-27B}
& Zero-Memory          & 0.6353 & 0.8956 & \third{0.9706} & 0.9734 & 0.9283 & 0.7592 & \best{1.0000} & \third{0.9915} \\
& Static-Memory        & \third{0.6382} & 0.8997 & 0.9696 & 0.9748 & 0.9309 & 0.7682 & \best{1.0000} & \best{0.9972} \\
& Random-Memory        & 0.6296 & 0.8979 & 0.9677 & 0.9763 & 0.9265 & 0.7649 & \best{1.0000} & \second{0.9943} \\
& Cluster-Center       & 0.6353 & \third{0.9015} & \second{0.9725} & \second{0.9777} & \second{0.9323} & 0.7692 & \best{1.0000} & \best{0.9972} \\
& Cluster-Nearest      & 0.6353 & 0.8946 & 0.9634 & 0.9687 & 0.9262 & 0.7642 & \best{1.0000} & \third{0.9915} \\
& Sparse-Select-BM25   & 0.6268 & 0.8976 & \third{0.9706} & 0.9763 & 0.9282 & 0.7622 & \best{1.0000} & \best{0.9972} \\
& MMR-Select           & 0.6268 & 0.8971 & 0.9653 & 0.9720 & 0.9248 & \third{0.7694} & \best{1.0000} & \second{0.9943} \\
& Dense-Select         & \second{0.6410} & \second{0.9022} & 0.9696 & \third{0.9767} & \third{0.9320} & \second{0.7732} & \best{1.0000} & \second{0.9943} \\
& \textbf{MSFC (ours)} & \best{0.6581} & \best{0.9048} & \best{0.9753} & \best{0.9805} & \best{0.9337} & \best{0.7751} & \best{1.0000} & \best{0.9972} \\

\bottomrule
\end{tabular}
\caption{Memory selection results. For MSFC on Qwen3.5-9B ($n=32$, $k=4$), Acc-L0 is the mean exact match rate over two runs on the same 351 test examples. For rows with JSON $=1.0000$, we estimate Acc-L1 from the displayed component means. Bold values in \textcolor{red}{\textbf{red}}, \textcolor{blue}{\textbf{blue}}, and \textbf{black} denote the three highest distinct scores per model and metric. For Acc-L1 on 4B, we mark only the best score because the Cluster-Center entry is an upper bound.}
\label{tab:qwen35_family_results}
\end{table*}

\subsection{Experimental Setup}

\paragraph{LLM Backbones.}
We use the 4B, 9B, and 27B models from the Qwen3.5 family~\citep{qwen3.5}. Appendix~\ref{experimental_results} reports additional results for GPT-4o~\citep{hurst2024gpt} and Qwen3-Max~\citep{qwen3max2025}.

\paragraph{Embedding and Reranker.}
For memory retrieval, we use \texttt{bge-base-en-v1.5}~\cite{xiao2024c}. MSFC applies a learned scoring head to the concatenated embeddings. PreRank-Select uses a separate pretrained cross-encoder.

\paragraph{Inference Configuration.}
The local inference pipeline supports vLLM~\cite{kwon2023efficient}. The function-calling LLM remains frozen during memory selection and generation.

\paragraph{Memory Selection Pipeline.}
Given a query, we first retrieve $n=32$ candidate memory items using dense retrieval, followed by reranking. The top $k=4$ memory items are selected and inserted into the prompt in descending score order by default. The prompt follows the structured format described in Appendix~\ref{sec:appendix_toolcall}.

\paragraph{Reranker Training.}
The NumPy implementation trains only the scoring head on fixed embeddings using the zero-margin loss in Eq.~\eqref{eq:loss_function}. By default, it takes one full-batch gradient descent step per epoch at a learning rate of $10^{-3}$ for up to 50 epochs. Early stopping monitors the mean within-query Spearman correlation between predicted scores and utility labels over training queries with at least two candidates. Training stops after 10 epochs without improvement, and the final weights are saved.

\subsection{Compared Methods}

We compare our method against a diverse set of memory selection strategies:

\begin{enumerate}
\item \textbf{Zero-Memory}: The model performs function calling without memory items.

\item \textbf{Static-Memory}: A fixed set of memory items is used for all queries.
\item \textbf{Random-Memory}: Memory items are sampled without replacement for each query.

\item \textbf{MMR-Select}: Maximal marginal relevance balances query relevance and redundancy with previously selected memories~\citep{carbonell1998mmr}.
\item \textbf{Dense-Select}: Memory items are selected via dense retrieval based on embedding similarity.

\item \textbf{PreRank-Select}: We rerank dense candidates with \texttt{bge-reranker-v2-m3}~\citep{bgereranker2024} without task-specific fine-tuning. We report its error rates in Table~\ref{tab:error_analysis}.

\item \textbf{Sparse-Select-BM25}: Memory selection uses BM25-based sparse retrieval~\cite{Robertson2009ThePR}.

\item \textbf{Cluster-Center}: This method ranks one representative per bucket by query relevance.

\item \textbf{Cluster-Nearest}: This method selects the most relevant item in each bucket, then ranks the selected items.

\end{enumerate}

\subsection{Main Results}

Table~\ref{tab:qwen35_family_results} summarizes the results on the Qwen3.5 model family. Across all three model scales, \textbf{MSFC} ranks first on both \textbf{Acc-L0} and \textbf{Acc-L1}. Compared with the dense retrieval baseline, \textbf{Dense-Select}, MSFC improves Acc-L0 by 0.0057, 0.0128, and 0.0171 on Qwen3.5-4B, Qwen3.5-9B, and Qwen3.5-27B, respectively. The corresponding Acc-L1 gains are 0.0140, 0.0120, and 0.0026. MSFC also obtains the strongest or tied-strongest results on most auxiliary metrics, including function accuracy, function-level F1, argument-key F1, argument-value exact match, and the schema check. Table~\ref{tab:significance} gives additional comparisons on Qwen3.5-9B.

\textbf{Dense-Select}, \textbf{Sparse-Select-BM25}, and \textbf{MMR-Select} provide useful query-conditioned memories, but their Acc-L0 and Acc-L1 scores are lower than those of MSFC. \textbf{Cluster-Center} and \textbf{Cluster-Nearest} improve over fixed or random memory in some cases. On Qwen3.5-4B, MSFC exceeds the Acc-L1 upper bound for Cluster-Center. The gap between \textbf{Zero-Memory} and MSFC is largest on Qwen3.5-4B and smallest on Qwen3.5-27B. Relative to Dense-Select, the largest Acc-L0 gain occurs on 27B and the largest Acc-L1 gain on 4B.

\begin{table*}[ht]
\centering
\footnotesize
\begin{tabular}{lllcc}
\toprule
\textbf{Strategy} & \textbf{Retrieval Input} & \textbf{Memory Representation} & \textbf{Acc-L0} & \textbf{Acc-L1} \\
\midrule
Q$\rightarrow$Q (reference) & Query & Memory query & \textbf{0.6268} & \textbf{0.8900} \\
Q$\rightarrow$(Q+Tools) & Query & Memory query + tool schema & 0.6125 & 0.8863 \\
Q$\rightarrow$(Q+Tools+Calls) & Query & Memory query + tool schema + function call & 0.6097 & 0.8849 \\
Q$\rightarrow$Calls & Query & Function call only & 0.5897 & 0.8816 \\
(Q+Tools)$\rightarrow$Q & Query + tool schema & Memory query & 0.6154 & 0.8877 \\
Tools$\rightarrow$Q & Tool schema only & Memory query & 0.5926 & 0.8833 \\
\bottomrule
\end{tabular}
\caption{
\label{tab:results_ablation_retrieval}
Ablation results for different memory retrieval strategies on Qwen3.5-9B. Q$\rightarrow$Q encodes only the user query on each side.
}
\end{table*}

\begin{table}[ht]
\centering
\begin{tabular}{lcccc}
\toprule
\textbf{Model} & \textbf{$n$} & \textbf{$k$} & \textbf{Acc-L0} & \textbf{Acc-L1} \\
\midrule
Qwen3.5-9B & 8  & 4 & \second{0.6239} & \second{0.8902} \\
Qwen3.5-9B & 32 & 4 & \best{0.6339}   & \best{0.8974} \\
Qwen3.5-9B & 64 & 4 & \second{0.6239} & \third{0.8875} \\
\bottomrule
\end{tabular}
\caption{
Candidate size $n$ with $k=4$ on Qwen3.5-9B.
Colors follow Table~\ref{tab:qwen35_family_results}.
}
\label{tab:n_sensitivity_msfc}
\end{table}

\begin{table}[ht]
\centering
\begin{tabular}{lcccc}
\toprule
\textbf{Model} & \textbf{$n$} & \textbf{$k$} & \textbf{Acc-L0} & \textbf{Acc-L1} \\
\midrule
Qwen3.5-9B & 32 & 1 & \third{0.5983}  & \third{0.8790} \\
Qwen3.5-9B & 32 & 4 & \best{0.6339}   & \best{0.8974} \\
Qwen3.5-9B & 32 & 8 & \second{0.6211} & \second{0.8944} \\
\bottomrule
\end{tabular}
\caption{
Selected memory size $k$ with $n=32$ on Qwen3.5-9B.
Colors follow Table~\ref{tab:qwen35_family_results}.
}
\label{tab:k_sensitivity_msfc}
\end{table}

\subsection{Ablation Studies and Further Analysis}
\label{subsec:further_experiments}

\begin{table*}[ht]
\centering
\footnotesize
\begin{tabular}{lrrrrl}
\toprule
\textbf{Stage} & \textbf{Prompt Tokens} & \textbf{Completion Tokens} & \textbf{Time (s)} & \textbf{Time (min)} & \textbf{Type} \\
\midrule
Utility-label construction & 22,453,131 & 2,054,707 & 51,105.45 & 851.76 & One-time offline \\
Final MSFC inference & 302,087 & 18,432 & 470.35 & 7.84 & Online \\
\bottomrule
\end{tabular}
\caption{
\label{tab:cost_overhead}
Cost and latency analysis of the MSFC pipeline on Qwen3.5-9B.
Utility-label construction is a one-time offline process for constructing supervision signals for memory utility estimation, while final MSFC inference is measured on the IID test split.
Times refer to the full stage on the corresponding split.
Dense retrieval and MSFC reranking require no additional LLM calls.
}
\end{table*}

\begin{table*}[ht]
\centering
\footnotesize
\setlength{\tabcolsep}{2.3pt}
\begin{tabular}{lccccccc}
\toprule
\textbf{Method} & \textbf{Wrong Func.} & \textbf{Missing Arg.} & \textbf{Wrong Value} & \textbf{Extra Arg.} & \textbf{Extra Call} & \textbf{Invalid JSON} & \textbf{Hallucinated Func.} \\
\midrule
Zero-Memory & 0.4587 & 0.4929 & 0.1567 & 0.0969 & 0.0114 & 0.0114 & 0.4501 \\
Dense-Select & 0.0228 & 0.0826 & 0.2849 & 0.1368 & 0.0171 & 0.0057 & 0.0085 \\
PreRank-Select & 0.0199 & 0.0741 & 0.2934 & 0.1368 & 0.0142 & 0.0057 & 0.0085 \\
MMR-Select & 0.0199 & 0.0798 & 0.3077 & 0.1396 & 0.0228 & 0.0085 & 0.0028 \\
\textbf{MSFC (ours)} & 0.0114 & 0.0855 & 0.2963 & 0.1368 & 0.0256 & 0.0057 & 0.0000 \\
\bottomrule
\end{tabular}
\caption{
\label{tab:error_analysis}
Error breakdown on the IID test split using Qwen3.5-9B.
Each value reports the proportion of test instances containing the corresponding error type.
Error categories can overlap.
}
\end{table*}

\noindent \textbf{Cost and error analysis.}
Beyond aggregate accuracy, we further analyze the computational overhead and error patterns of MSFC on Qwen3.5-9B.
As shown in Table~\ref{tab:cost_overhead}, the main additional cost of MSFC lies in the one-time offline construction of utility labels, which requires 22.45M prompt tokens and 2.05M completion tokens.
In contrast, online MSFC inference on the IID test split requires 302K prompt tokens, 18K completion tokens, and 7.84 minutes, while dense retrieval and MSFC reranking introduce no additional LLM calls.
Most of the token cost therefore comes from offline utility labeling.

Table~\ref{tab:error_analysis} provides a finer-grained reliability analysis.
Compared with Dense-Select and other retrieval-based baselines, MSFC achieves the lowest wrong-function rate and produces no hallucinated function calls on the IID test split.
Compared with Dense-Select, MSFC has higher rates of incorrect argument values and extra calls. The improvements in function selection therefore do not extend to every error category.

\noindent \textbf{Ablation on the memory retrieval strategy.}
The effectiveness of memory selection critically depends on how memory items are represented and matched to the query. We use a \textbf{Query-to-Query} retrieval strategy, where both the input query and memory items are encoded based solely on their user-query component.

To systematically analyze alternative design choices, we explore several variants that incorporate additional structural information from memory items or modify the retrieval query:

\begin{enumerate}
\item \textbf{Q$\rightarrow$(Q+Tools)}: Each memory item is encoded by concatenating the user query and the available tool specifications.

\item \textbf{Q$\rightarrow$(Q+Tools+Calls)}: Each memory item is encoded using the full triplet of user query, available tools, and ground-truth function calls.

\item \textbf{Q$\rightarrow$Calls}: Memory items are represented using only the function calling outputs, discarding the original query.

\item \textbf{(Q+Tools)$\rightarrow$Q}: The retrieval query is augmented with available tools, while memory items remain query-based.

\item \textbf{Tools$\rightarrow$Q}: Retrieval is performed using only the available tools from the test instance.
\end{enumerate}

Table~\ref{tab:results_ablation_retrieval} summarizes the results. We observe that \textbf{Query-to-Query} retrieval achieves the highest scores on both \textbf{ACC-level 0 (Acc-L0)} and \textbf{ACC-level 1 (Acc-L1)}. This suggests that preserving the original query semantics is most effective for identifying high-utility memory items under the memory selection paradigm.

Adding tool specifications or function calls to the memory representation lowers both scores. Notably, the \textbf{Q$\rightarrow$Calls} variant has the lowest Acc-L0 and Acc-L1 scores among the six representations.

Furthermore, strategies that rely primarily on tool specifications (e.g., \textbf{Tools$\rightarrow$Q}) show clear performance degradation. This is expected, as tool descriptions capture functional capabilities but lack user-intent semantics, which are essential for accurate function calling. Overall, these findings highlight that effective memory selection should prioritize \textit{query-level semantic alignment} over auxiliary structural signals.

\noindent \textbf{Sensitivity to candidate and memory sizes.}
In our main setting, we use $n=32$ retrieved candidates and select $k=4$ memory items. To better understand the effect of these hyperparameters, we separately vary the candidate size $n$ and the selected memory size $k$. As shown in Tables~\ref{tab:n_sensitivity_msfc} and~\ref{tab:k_sensitivity_msfc}, the highest scores among the tested configurations occur at $n=32, k=4$, suggesting that increasing the memory quantity alone does not necessarily improve function-calling accuracy.

\noindent \textbf{Qualitative case study.}
To complement the quantitative error analysis in Table~\ref{tab:error_analysis}, Figure~\ref{fig:case_study_msfc} in Appendix~\ref{experimental_results} illustrates a case in which the Dense/PreRank example includes an extra argument while MSFC preserves the required argument structure.

\noindent \textbf{Performance on other LLM backbones.}
Appendix~\ref{experimental_results} presents additional results for GPT-4o and Qwen3-Max.

\section{Conclusions}

We introduced \textbf{MSFC}, an inference-time framework for improving LLM function calling through utility-aware memory selection without updating the LLM backbone. Instead of selecting demonstrations by semantic similarity alone, MSFC learns to rerank memory items according to their expected contribution to structured-call correctness. Experiments on a unified benchmark built from ToolACE, Hammer, and xLAM show that MSFC scores higher than similarity- and diversity-based baselines across all three Qwen3.5 model sizes on both \textbf{Acc-L0} and \textbf{Acc-L1}. On Qwen3.5-9B, selecting four demonstrations from 32 candidates yields the highest scores among the tested settings.

\section*{Limitations}

\textbf{MSFC} has several limitations. First, the proposed utility-aware reranker relies on supervised signals derived from generation outcomes (e.g., Acc-L1), which introduces additional computational overhead and may limit scalability when the memory bank grows large, compared to lightweight baselines such as \textbf{Dense-Select} or \textbf{Sparse-Select (BM25)}~\cite{Robertson2009ThePR}. Second, although our unified benchmark (ToolACE, Hammer, xLAM) improves coverage, it may not fully capture the long-tail diversity and evolving schemas of real-world tool ecosystems, potentially affecting generalization to unseen APIs or compositional workflows. Third, our framework assumes a relatively clean and static memory bank. In dynamic or noisy environments, error propagation from low-quality or outdated memory items could degrade performance, especially given the sensitivity of structured function calling to argument-level perturbations. Finally, while we report results for multiple LLM backbones, we do not extensively study cross-lingual settings or extremely low-resource scenarios, where both retrieval quality and utility estimation may behave differently, as also suggested by prior work on demonstration selection and retrieval mismatch~\cite{Li2023UnifiedDR,rubin2021learning}. Future work will evaluate MSFC under cross-source OOD settings, including source-disjoint, tool-disjoint, and schema-disjoint splits, to more directly assess whether utility-aware memory selection generalizes beyond the IID setting.

Our current benchmark primarily focuses on solvable single-call or shallow function-calling cases, and therefore does not fully cover nested executable sequences, abstention-aware decisions, stateful multi-step interactions, or wild user behaviors with implicit intents across dialogue turns. Extending MSFC to nested API-call dependencies, when-not-to-call decisions, and realistic multi-turn tool-use settings remains an important direction for future work~\cite{basu-etal-2025-nestful,patil2025berkeley,ross2025when2call,wildtoolbench2026,xu2025reducing}. Another promising direction is to jointly model memory utility and tool-sequence structure, since multi-step agents may benefit from historical transition patterns and parameter-level dependencies rather than selecting demonstrations independently at each step. Recent preprint work on dynamic tool selection points to a similar direction~\citep{autotool2026}.

\section*{Declaration of generative AI use}

The authors used ChatGPT and DeepSeek for writing, technical editing, and checks of equations, tables, references, and implementation details. The authors take responsibility for the content of the manuscript.

\apptocmd{\thebibliography}{%
  \setlength{\itemsep}{1pt plus 1pt minus 1pt}%
  \setlength{\parskip}{0pt}}{}{}
\bibliography{references}

\clearpage
\appendix
\raggedbottom

\section{Function Calling Prompt Templates}
\label{sec:appendix_toolcall}

This section presents an illustrative single-call prompt template for our \textbf{Memory-Selection-based Function Calling (MSFC)} framework. The selected \textit{memory items} are inserted into the prompt to guide function calling.

\subsection{Template Overview}

Given a query $x_q$, we construct a prompt consisting of four components, namely (i) selected memory items $\mathcal{Z}_{\text{sel}}$, (ii) task instructions and output format, (iii) available function specifications, and (iv) the current user query.

\begin{lstlisting}
<memory_items>
<memory_placeholder>
</memory_items>
Instruction: Solve the following user request via function calling.

**Output Requirements**
1. Select the most appropriate function from the available functions.
2. Generate the function call with properly grounded arguments.

**Output Format**
<function_call>
{"name": "function_name",
 "arguments": {"arg_name": "arg_value"}}
</function_call>

**Important Notes**
1. Use the examples in the memory block as a guide.
2. The JSON object must follow the selected function specification.

**Available Functions**
<function_spec_placeholder>

<user>
<query_placeholder>
</user>
\end{lstlisting}

\subsection{Design Principles}

The template is designed to explicitly separate different sources of information:

\begin{itemize}
\item \textbf{Memory Items}: A set of selected query--response pairs $(x_j, y_j)$ from the memory bank, chosen via utility-aware memory selection. These memory items demonstrate how user queries are mapped to structured function calls.
\item \textbf{Instructions}: A standardized specification of the function calling task, including output constraints and schema requirements.
\item \textbf{Function Specifications}: A list of candidate functions, including names, descriptions, and argument schemas.
\item \textbf{User Query}: The current request, shown separately from the demonstrations.
\end{itemize}

This modular design separates function selection and argument grounding from unrelated natural language generation. MSFC selects the demonstrations using predicted \textit{generation utility}.

\subsection{Function Specification Format}

Each function is defined by its name, description, and argument schema. A concrete example is shown below:

\begin{lstlisting}
1. Name: property_details
Description: Fetch property details by ID or address.
Arguments: {
  "property_id": {"type": "str",
    "default": "1497548641"},
  "address": {"type": "str",
    "default": ""}
}

2. Name: get_news
Description: Retrieve news from a specified page.
Arguments: {
  "page": {"type": "int", "default": 1}
}

3. Name: get_lottery_result_by_date
Description: Retrieve lottery results for a given date.
Arguments: {
  "date": {"type": "str",
    "format": "YYYY-MM-DD"}
}
\end{lstlisting}

In this single-call example, the model selects one function and supplies arguments consistent with the request. A lookup by address can omit the property ID.

\subsection{Memory Item Format}

Each memory item follows a consistent structure:

\begin{lstlisting}
<user>Fetch property details for ID 456.</user>
<function_call>
{"name": "property_details",
 "arguments": {"property_id": "456"}}
</function_call>
\end{lstlisting}

These memory items encode both structural patterns (JSON format, schema compliance) and decision strategies (function selection and argument grounding). Under the memory selection paradigm, items with the highest predicted utility are included to improve both \textbf{Acc-L0} and \textbf{Acc-L1}.

\subsection{Execution Workflow}

At inference time, the function calling process proceeds as follows:

\begin{enumerate}
\item Retrieve candidate memory items from the memory bank.
\item Apply the learned reranker to select $\mathcal{Z}_{\text{sel}}$.
\item Construct the prompt using the selected memory items and function specifications.
\item Place the generated call between the opening and closing \texttt{<function\_call>} tags.
\end{enumerate}

For this template, the parser extracts the JSON payload inside the \texttt{<function\_call>} tags. It also accepts untagged call objects and arrays of calls. The predictions are then evaluated using \textbf{Acc-L0} (exact match) and \textbf{Acc-L1} (weighted partial credit).

\subsection{Illustrative Example}

Consider the query: \textit{``Fetch property details for 123 Maple Street.''}
The expected JSON payload is

\begin{lstlisting}
{"name": "property_details",
 "arguments": {
    "address": "123 Maple Street"
 }}
\end{lstlisting}

The model infers the appropriate function and arguments based on both the function schema and the selected memory items. Importantly, the reasoning process is implicit, while the output strictly adheres to the structured format required for evaluation.

\section{Baseline Methods}

We compare our proposed \textbf{MSFC} framework with several representative \textit{memory selection} baselines for function calling. We denote the memory bank by $\mathcal Z=\{z_i\}_{i=1}^N$, where $z_i=(x_i,y_i)$.

\begin{table*}[!t]
\centering
\scriptsize
\begin{tabular}{lcccccc}
\toprule
\textbf{Comparison}
& \textbf{Baseline Acc-L0} & \textbf{MSFC Acc-L0} & \textbf{$\Delta$ Acc-L0}
& \textbf{Baseline Acc-L1} & \textbf{MSFC Acc-L1} & \textbf{$\Delta$ Acc-L1} \\
\midrule
MSFC vs. Dense-Select       & 0.6211 & 0.6339 & +0.0128 & 0.8854 & 0.8974 & +0.0120 \\
MSFC vs. MMR-Select         & 0.5897 & 0.6339 & +0.0442 & 0.8806 & 0.8974 & +0.0168 \\
MSFC vs. Sparse-Select-BM25 & 0.5954 & 0.6339 & +0.0385 & 0.8785 & 0.8974 & +0.0189 \\
MSFC vs. Cluster-Nearest    & 0.6040 & 0.6339 & +0.0299 & 0.8843 & 0.8974 & +0.0131 \\

\bottomrule
\end{tabular}
\caption{
\label{tab:significance}
Score differences on Qwen3.5-9B.
Each $\Delta$ is the MSFC score minus the corresponding baseline score, using the values displayed in Table~\ref{tab:qwen35_family_results}.
}
\end{table*}

\begin{table*}[!t]
\centering
\scriptsize
\begin{tabular}{lccccc}
\toprule
\textbf{Split} & \textbf{Samples} & \textbf{Unique Queries} & \textbf{Unique Called Functions} & \textbf{Query Overlap} & \textbf{Called-function Overlap} \\
\midrule
Memory bank & 1408 & 1396 & 1297 & 1256 & 1176 \\
Reranker train & 1268 & 1256 & 1176 & 1256 & 1176 \\
Reranker validation & 140 & 140 & 138 & 0 & 17 \\
IID test & 351 & 351 & 339 & 4 & 46 \\
Seen-tool test & 57 & 57 & 46 & 4 & 46 \\
Unseen-tool test & 294 & 294 & 293 & 0 & 0 \\
\bottomrule
\end{tabular}
\caption{
\label{tab:split_statistics}
Dataset split statistics. The two bottom rows partition the IID test split.
The overlap columns count distinct queries and gold function names shared with the reranker training split.
}
\end{table*}

\paragraph{Dense-Select.}
This method selects memory items based on dense semantic similarity.
Given a query $x_q$, an encoder $\mathcal{E}$ maps the query and each memory item to dense vectors:
\begin{equation}
\mathbf{q} = \mathcal{E}(x_q), \quad \mathbf{d}_i = \mathcal{E}(x_i).
\end{equation}
The similarity between the query and memory items is computed using cosine similarity:
\begin{equation}
\text{sim}(\mathbf{q}, \mathbf{d}_i) = \frac{\mathbf{q} \cdot \mathbf{d}_i}{\|\mathbf{q}\|\|\mathbf{d}_i\|}.
\end{equation}
The selected items are
\begin{equation}
\mathcal{Z}_{\text{sel}} = \operatorname{Top}_{k}(\mathcal{Z},f),\quad f(z_i)=\text{sim}(\mathbf{q},\mathbf{d}_i).
\end{equation}
To ensure scalability, Approximate Nearest Neighbor (ANN) search is typically used~\cite{andoni2018approximate}. This method assumes that semantically similar queries correspond to similar function-calling behaviors.

\paragraph{Sparse-Select (BM25).}
This baseline performs sparse retrieval using BM25~\cite{Robertson2009ThePR}, which ranks memory items based on lexical overlap. Let $f_{ti}$ be the frequency of token $t$ in $x_i$ and $\bar{d}$ the average memory-query length. With $K_i=k_1(1-b+b|x_i|/\bar{d})$, the score is
\begin{equation}
\begin{aligned}
&\operatorname{BM25}(x_q,x_i)\\
&\quad=\sum_{t\in x_q}\operatorname{IDF}(t)
\frac{f_{ti}(k_1+1)}{f_{ti}+K_i}.
\end{aligned}
\label{eq:bm25}
\end{equation}
For $n_t$ memory queries containing token $t$ among $N$ queries, the inverse document frequency is
\begin{equation}
\text{IDF}(t) = \log\left(\frac{N - n_t + 0.5}{n_t + 0.5} + 1\right).
\end{equation}
The top-$k$ scoring memory items are selected for $\mathcal{Z}_{\text{sel}}$. Compared to dense retrieval, this method relies purely on term matching and does not capture semantic similarity.

\paragraph{PreRank-Select.}
This method extends Dense-Select by introducing a pretrained reranker to refine the initially retrieved candidates. Given the dense candidate set $\mathcal{Z}_{\text{cand}}$, a pretrained cross-encoder scores the query and each candidate query jointly.
\begin{equation}
g(z_i) = \text{Reranker}(x_q, x_i).
\end{equation}
The final selection is
\begin{equation}
\mathcal{Z}_{\text{sel}} = \operatorname{Top}_{k}(\mathcal{Z}_{\text{cand}}, g).
\end{equation}
Unlike MSFC, this reranker is not trained with function-calling utility signals, and thus may not align well with downstream performance.

\paragraph{Cluster-Center.}
Cluster-Center assigns each memory query to a bucket by summing its character codes modulo the number of buckets. Let $\mathcal{C}_b$ be a nonempty bucket and $\ell_i$ the token count of $x_i$. Its mean length is
\begin{equation}
\bar{\ell}_b = \frac{1}{|\mathcal{C}_b|}\sum_{z_i\in\mathcal{C}_b}\ell_i .
\end{equation}
Each bucket contributes the representative
\begin{equation}
z_b^* = \arg\min_{z_i\in\mathcal{C}_b}|\ell_i-\bar{\ell}_b|.
\end{equation}
Representatives are ranked by lexical similarity to the query, and up to $k$ are selected.

\paragraph{Cluster-Nearest.}
Using the same buckets, this method selects the most relevant memory item in each nonempty bucket,
\begin{equation}
z_b^* = \arg\max_{z_i\in\mathcal{C}_b} \operatorname{sim}_{\rm lex}(x_q,x_i).
\end{equation}
Up to $k$ representatives are retained in order of relevance. Here lexical similarity divides the sum of the shared token counts (the smaller count for each token) by the product of the two token-count vectors' Euclidean norms.

\paragraph{MMR-Select.}
Starting from the top $n$ lexical matches, maximal marginal relevance~\citep{carbonell1998mmr} selects the next item by maximizing
\begin{align*}
&\lambda\operatorname{sim}_{\rm lex}(x_q,x_i)\\
&\quad -(1-\lambda)\max_{z_j\in S}\operatorname{sim}_{\rm lex}(x_i,x_j),
\end{align*}
where $S$ is the set of previously selected items and the redundancy term is zero for the first item.

\paragraph{Random-Memory.}
For each query, this baseline samples $k$ items without replacement from the memory bank.

\paragraph{Static-Memory.}
This baseline uses a fixed subset of memory items for all queries, i.e.,
\begin{equation}
\mathcal{Z}_{\text{sel}} = \{z_1, z_2, \dots, z_k\},
\end{equation}
independent of $x_q$. While simple, it lacks query adaptivity and often fails to generalize across diverse function-calling scenarios.

\paragraph{Zero-Memory.}
This method does not use any memory items:
\begin{equation}
\mathcal{Z}_{\text{sel}} = \emptyset.
\end{equation}
The LLM performs function calling solely based on the input query and function specifications. This serves as a zero-shot baseline.

\section{Experimental Setup and Metrics}
\label{sec:setupapp}

\subsection{Data splits}
Table~\ref{tab:split_statistics} reports the split sizes and overlaps. The seen-tool subset contains test instances with at least one gold function name seen in reranker training. The remaining instances form the unseen-tool subset.

\subsection{Evaluation metrics}

Table~\ref{tab:metric_definitions} summarizes the evaluation metrics. By default, argument values are compared for equality after normalization. When all outputs parse, mean Acc-L1 equals the weighted sum of the Func-F1, ArgKey-F1, and ArgVal-EM means. Otherwise, the sum is an upper bound since failed parses receive zero credit. For MSFC on Qwen3.5-9B, the means in Table~\ref{tab:qwen35_family_results} give 0.89737, which rounds to 0.8974. For Cluster-Center on Qwen3.5-4B, the sum is 0.84516, so Acc-L1 is at most 0.8452 to four decimal places.

\begin{table*}[!t]
\centering
\scriptsize
\begin{tabularx}{\textwidth}{@{}ll>{\raggedright\arraybackslash}X@{}}
\toprule
\textbf{Metric} & \textbf{Level} & \textbf{Definition} \\
\midrule
Acc-L0 & Exact match & Binary match of the normalized call sequence, including function names, keys, and values, subject to parsing and schema checks. \\
ToolAcc & Function level & Number of aligned name matches divided by the larger call count. Two empty sequences score one. \\
Func-F1 & Function level & F1 over the multisets of predicted and gold function names. \\
ArgKey-F1 & Argument keys & F1 over argument keys. Matches require aligned calls with the same name. \\
ArgVal-EM & Argument values & Correct values for matched keys divided by the total number of gold arguments. With no gold arguments, the score is one only if no arguments are predicted. \\
Structured-F1 & Structured output & Multiset F1 over indexed function names and indexed name--key--value tuples. \\
JSON & Parsing & The function-call parser accepts the extracted payload ($J=1$). Invalid JSON is $1-J$. \\
Schema & Parsed calls & Every parsed call names an available tool and includes its required keys. Empty call lists pass. Extra keys and value types are not checked. \\
Acc-L1 & Fine-grained & Weighted combination of Func-F1 (0.4), ArgKey-F1 (0.3), and ArgVal-EM (0.3), set to zero on parsing failure. \\

\bottomrule
\end{tabularx}
\caption{
\label{tab:metric_definitions}
Evaluation metrics for function calling. Calls are aligned by position by default. F1 is one when both collections of units are empty.
}
\end{table*}

\section{More Experimental Results}
\label{experimental_results}
\begin{figure*}[t]
\centering
\includegraphics[width=1\textwidth]{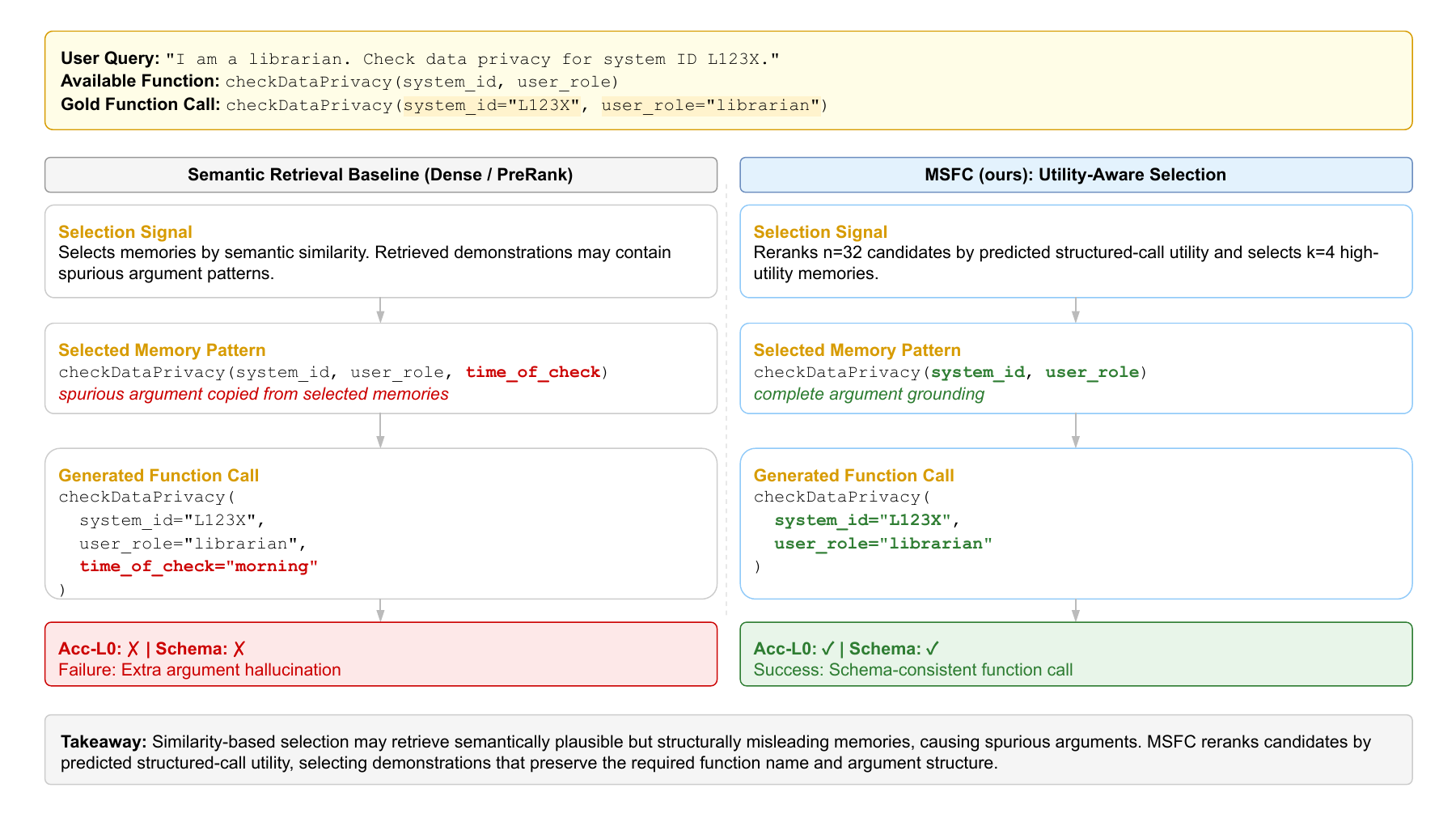}
\caption{
Illustrative case for Qwen3.5-9B. The Dense/PreRank example adds \texttt{time\_of\_check}, which is absent from the displayed function signature. MSFC returns the two requested arguments. The Schema marks here indicate agreement with the full signature. The automatic Schema diagnostic in Table~\ref{tab:metric_definitions} checks only function names and required keys.
}
\label{fig:case_study_msfc}
\end{figure*}

Table~\ref{tab:results_different_backbones} separates published results for Llama~3 8B~\citep{dubey2024llama} and Mistral 7B~\citep{mistral_7b} from the additional MSFC results. Figure~\ref{fig:case_study_msfc} illustrates the argument-level example.

\begin{table*}[!t]
\centering
\scriptsize
\begin{tabular*}{.475\textwidth}{@{\extracolsep{\fill}}lcc@{}}
\toprule
\multicolumn{3}{c}{\textbf{Published reference means}}\\
\textbf{Method} & \textbf{Acc (Coarse)} & \textbf{Acc (Fine)} \\

\midrule
\multicolumn{3}{c}{\textbf{\textit{Llama 3 8B}}} \\
\midrule
No-Demo & 0.183 & 0.294 \\
Fixed demos & 0.488 & 0.581 \\
DemoDense & 0.576 & 0.687 \\
\textbf{DRanker} & \textbf{0.595} & \textbf{0.692} \\

\midrule
\multicolumn{3}{c}{\textbf{\textit{Mistral 7B}}} \\
\midrule
No-Demo & 0.153 & 0.218 \\
Fixed demos & 0.504 & 0.592 \\
DemoDense & 0.606 & 0.725 \\
\textbf{DRanker} & \textbf{0.634} & \textbf{0.758} \\

\bottomrule
\end{tabular*}\hfill
\begin{tabular*}{.475\textwidth}{@{\extracolsep{\fill}}lcc@{}}
\toprule
\multicolumn{3}{c}{\textbf{Additional MSFC comparisons}} \\
\textbf{Method} & \textbf{Acc-L0} & \textbf{Acc-L1} \\
\midrule
\multicolumn{3}{c}{\textbf{\textit{GPT-4o}}} \\
\midrule
Zero-Memory & 0.746 & 0.874 \\
Static-Memory & 0.759 & 0.893 \\
Dense-Select & 0.766 & 0.904 \\
\textbf{MSFC (ours)} & \textbf{0.783} & \textbf{0.921} \\

\midrule
\multicolumn{3}{c}{\textbf{\textit{Qwen3-Max}}} \\
\midrule
Zero-Memory & 0.786 & 0.917 \\
Static-Memory & 0.801 & 0.925 \\
Dense-Select & 0.824 & 0.932 \\
\textbf{MSFC (ours)} & \textbf{0.833} & \textbf{0.938} \\

\bottomrule
\end{tabular*}

\caption{
\label{tab:results_different_backbones}
Additional backbone results. The left panel gives the means from Table~5 of \citet{dong2026dranker} using their original methods and metrics. The right panel reports Acc-L0 and Acc-L1 for GPT-4o and Qwen3-Max.
}
\end{table*}

\end{document}